\documentclass[5p,times,twocolumn,authoryear]{elsarticle}%

\usepackage{graphicx}
\usepackage{xurl}
\usepackage{subcaption}
\usepackage{booktabs}
\usepackage{tabularx}
\usepackage{multirow}
\usepackage{makecell}
\usepackage{amsmath,amssymb}
\usepackage{float}
\usepackage{lscape}
\usepackage{comment}

\journal{International Journal of Applied Earth Observation and Geoinformation}

\begin{document}

\begin{frontmatter}

\title{GeoRefiner: Ephemeris- and Attitude-Free Georeferencing of Satellite Imagery via Deep Feature Matching and Rational Function Models}

\author[label1,label3]{Luca Marini\corref{cor1}}
\cortext[cor1]{Corresponding author}
\ead{L.Marini@tudelft.nl}

\author[label2]{Joris Timmermans}
\author[label3,label4]{Gabriele Meoni}
\author[label1]{Jian Guo}
\affiliation[label1]{organization={Faculty of Aerospace Engineering, Delft University of Technology},
addressline={Kluyverweg 1},
city={Delft},
postcode={2629 HS},
country={The Netherlands}}
\affiliation[label3]{
organization={$\Phi$-lab, ESRIN, European Space Agency (ESA)}, 
addressline={Via Galileo Galilei 1}, 
city={Frascati}, 
postcode={00044}, 
country={Italy}}
\affiliation[label2]{
organization={Faculty of Civil Engineering and Geosciences, Delft University of Technology}, 
addressline={Stevinweg 1}, 
city={Delft}, 
postcode={2628 CN}, 
country={The Netherlands}}
\affiliation[label4]{
organization={Implementation Office, Technology Department, ESRIN, European Space Agency (ESA)}, 
addressline={Via Galileo Galilei 1}, 
city={Frascati}, 
postcode={00044}, 
country={Italy}}

\begin{abstract}
Small satellites often lack accurate geolocation, limiting their use in precision Earth observation applications such as disaster monitoring. For $\Phi$sat-2, the observed onboard georeferencing errors reach 5.6--35.9\,km. We present GeoRefiner, a largely automated pipeline that corrects these errors without satellite ephemeris, attitude records, a sensor model or manually collected ground control points. GeoRefiner matches each tile against a temporally close Sentinel-2 L1C reference with deep feature matchers, assigns each correspondence a digital elevation model (DEM) height and fits a 3D rational function model (RFM) with height-free denominators from scratch. Because the correspondences contain many outliers, hypotheses are generated with a six-point first-order RFM and the full model is estimated by local optimization (RFM1-LO). Per-pixel georeferencing maps are obtained by inverting the RFM, and monotonicity-constrained refinement (MCR) replaces local coordinate reversals. On seven $\Phi$sat-2 tiles spanning coastal, urban, arid, forested and mountainous terrain, evaluated at 13--15 independent check points per tile, GeoRefiner reduces the RMSE with respect to Sentinel-2 to 4.9--18.4\,m (mean 10.6\,m). Among nine sparse and dense matchers, only RoMa stays below 19\,m at every site. Compared with RANSAC on the full RFM, RFM1-LO lowers the error in most matcher--site pairs and halves RoMa's worst-site error. DEM heights reduce the error 20-fold on Alpine terrain viewed about 12$^\circ$ off nadir, whereas an optional water filter and MCR bring no significant gain.
\end{abstract}


\end{frontmatter}

\section{Introduction}
\label{sec:intro}

Accurate georeferencing is a prerequisite for nearly every downstream Earth observation (EO) application, including multi-sensor fusion, change detection and disaster monitoring. When it is inaccurate, images cannot be correctly mapped, changes over time cannot be reliably detected \citep{dai1998effects}, and disaster features such as fire fronts cannot be localized within the required tolerance. The problem is growing with the trend towards small satellites \citep{de2023smallsats}, which exhibit lower positional and geometric accuracy than larger EO platforms \citep{jiao2020generic}. Table~\ref{tab:on_board_georef_err_and_spatial_res} lists CubeSats whose onboard georeferencing does not reach their own ground sampling distance (GSD).

\begin{figure}[h]
\centering
\includegraphics[width=8cm]{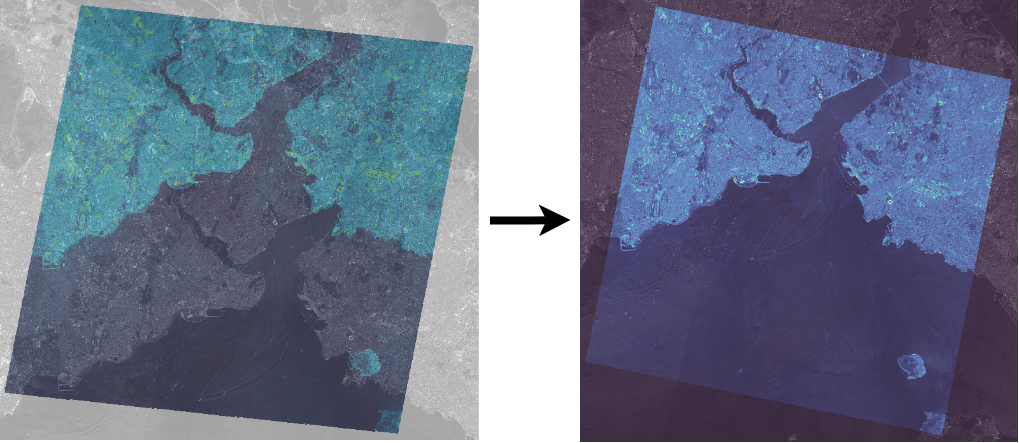}
\caption{$\Phi$sat-2 band 3 (pseudo-colour) over Sentinel-2 B04 (greyscale) at Istanbul, before correction (left; systematic northward shift) and after (right).}
\label{fig:original_and_corr_georef_err_Instanbul}
\end{figure}

Onboard geolocation requires precise attitude knowledge, accurate orbit positions and time synchronization between the images and the attitude data \citep{grotte2021ocean}. Small satellites rarely meet these requirements: they rely on low-cost sensors with noisy estimates \citep{chiatante2026memory}. Imperfect synchronization between image capture and attitude records and unmodeled geometric distortions in the sensor add further errors \citep{schottl2024real, chiatante2023onboard}. The combined effect is severe: $\Phi$sat-2 L1 tiles carry a declared geolocation accuracy of 200--400\,m \citep{melega2025development}, yet we observe systematic offsets of 5.6--35.9\,km (e.g.\ Figure~\ref{fig:original_and_corr_georef_err_Instanbul}). Because most of this error originates in the sensor measurements rather than in the projection model, a correction that does not depend on these measurements is required.

Georeferencing can be improved with manually measured ground control points (GCPs), which is time-consuming \citep{ijgi7060229}, or by image matching \citep{li2025deep}, in which correspondences with a well-georeferenced image from another satellite replace manual GCPs. Image matching requires processing power, storage and access to global reference archives, all limited on board small satellites \citep{11474746, marini2025semi}, whereas ground infrastructure offers full-resolution references, global digital elevation models (DEMs) and ample computing power. The correction is therefore better performed on the ground after downlink \citep{meoni2024unlocking, chen2025towards, chen_2026_24024726}.

$\Phi$sat-2 L1 products, however, include neither rational polynomial coefficients (RPCs) nor a usable sensor model, so an image-to-ground model must be fitted from scratch to automatically matched correspondences. These cover the scene unevenly, contain many outliers and, on oblique views of high-relief terrain, are affected by parallax. Which matchers provide adequate correspondences, and how robust estimation and elevation data should be used in this setting, is unclear (Section~\ref{sec:related_work}).

\begin{table}[t]
\centering
\scriptsize
\setlength{\tabcolsep}{2pt} 
\caption{Onboard geolocation accuracy (GA) of three CubeSats: declared specification where available, otherwise the uncorrected direct-georeferencing error reported in published evaluations (marked $^{\dagger}$).}
\label{tab:on_board_georef_err_and_spatial_res}
\begin{tabular}{p{4.5cm} c c}
\toprule
\textbf{Satellite} & \textbf{GSD (m)} & \textbf{GA} \\ \midrule
$\Phi$sat-2 \citep{melega2025development}  & 4.75       & 200--400 m        \\
HYPSO-1/-2 (\cite{chiatante2026memory})       & 160 $\times$ 590$^{\ddagger}$ & 7.8--97\,km$^{\dagger}$ \\
FOREST-2 (\cite{schottl2024real})           & 200     & "a few km"     \\
\bottomrule   
\end{tabular}

\smallskip
\footnotesize
$^{\dagger}$Error of the raw direct georeferencing from onboard attitude and position telemetry, i.e., \emph{before} the correction proposed in \cite{chiatante2026memory}; range over 15 captures (10 HYPSO-1, 5 HYPSO-2).\\
$^{\ddagger}$Across-track $\times$ along-track, HYPSO-1 Trondheim capture.
\end{table}

We therefore present GeoRefiner, a largely automated, ground-based pipeline that corrects georeferencing errors without satellite ephemeris, attitude data, a sensor model or manually collected GCPs. The main contributions are:
\begin{enumerate}
\item \textbf{GeoRefiner}, which fits a 3D rational function model (RFM) with height-free denominators from scratch to deep feature matches with a free Sentinel-2 L1C reference and Copernicus GLO-30 heights, and inverts it per pixel, reducing $\Phi$sat-2 errors of 5.6--35.9\,km to an RMSE of 4.9--18.4\,m with respect to Sentinel-2 (Section~\ref{sec:georef_procedure}).
\item \textbf{RFM1-LO}, an adaptation of LO-RANSAC to fitting RFMs from scratch, in which hypotheses come from six-point first-order RFMs and the full model is estimated only in the local optimization (Section~\ref{sec:robust}).
\item \textbf{A matcher benchmark} of nine sparse and dense feature matchers, evaluated by georeferencing error in meters at independent check points. Only RoMa stays below 19\,m at every site (Sections~\ref{sec:benchmark} and~\ref{res:feat_matchers_bench}).
\item \textbf{Ablations} of each pipeline component, which relate the benefit of the DEM to the viewing angle estimated from the fitted model (Section~\ref{res:abl_studies}).
\item \textbf{A public dataset} of corrected georeferencing maps for $\Phi$sat-2 tiles.
\end{enumerate}

Section~\ref{sec:related_work} reviews related work, Sections~\ref{sec:georef_procedure}--\ref{sec:experiments} describe the methodology, data and experimental design, Section~\ref{sec:results} reports the results, Section~\ref{sec:discussion} discusses them and Section~\ref{sec:conclusion} concludes.

\section{Background}
\label{sec:related_work}

\subsection{Georeferencing with rational function models}
\label{sec:bg_georef}
Georeferencing is the process of associating image coordinates
$(r,c)$ with geographic coordinates through physical or empirical models \citep{toutin2004geometric}. 
Physical models combine the sensor geometry with attitude and orbit state to project pixels into geographic space via collinearity equations. However, in small satellites, dedicated sensors have generally lower-accuracy \citep{jiao2020generic}. Therefore, the errors of these measurements propagate directly into the projected coordinates.
Empirical models estimate the image-to-ground relationship %
from ground control points (GCPs). %
Three-dimensional rational function models (3D RFMs) express the ground-to-image mapping $(X,Y,Z) \mapsto (r,c)$ as ratios of third-order polynomials \citep{tao2001comprehensive}, whose height terms capture look-angle and terrain-parallax effects that 2D polynomials cannot \citep{toutin2004geometric}.
A full third-order RFM has 78 free coefficients and requires at least 39 correspondences \citep{kaichang2003rational}, and its accuracy depends on their number, distribution, and elevation coverage \citep{toutin2004geometric}.

RFM fitting is commonly divided into terrain-independent and terrain-dependent approaches \citep{tao2001comprehensive}. Terrain-independent fitting uses a regular 3D grid of virtual control points generated by an existing sensor model. 
Terrain-dependent fitting uses GCPs directly and can be unstable away from them \citep{tao2001comprehensive}.
Regularized least squares with L-curve selection is widely used to stabilise both \citep{zhang2011rational}, and \citet{akiki2021robust} combine it with iterative reweighting in a %
solver designed for the terrain-independent case.
When imagery comes with vendor-supplied RPCs, %
residual errors are usually removed by an image-space shift \citep{fraser2003bias} or affine bias correction  \citep{grodecki2003block} estimated from a few GCPs, which can be collected automatically by matching against orthophotos \citep{ijgi7060229}. 
For CubeSats, \citet{aati2020optimization} refine the RFMs of PlanetScope and SkySat mainly from tie points between overlapping images. Both works start from the RFM coefficients delivered with the imagery.
However, $\Phi$sat-2 L1 products include neither RPCs nor a sensor model, so the RFM can be fitted terrain-dependently from scratch, with GCPs obtained by feature matching against a well-georeferenced reference.

\subsection{Feature matching}
\label{sec:bg_matching}
Feature matching establishes pixel correspondences between
two images depicting an overlapping scene. 
Sparse, detector-based methods detect and describe keypoints and then match them. The classical example is SIFT \citep{lowe2004distinctive}, whose handcrafted, scale-invariant descriptors are matched by nearest-neighbour search. Deep learning has since replaced these components with learned detectors and descriptors, such as SuperPoint \citep{detone2018superpoint}, DoG-HardNet \citep{mishchuk2017working}, ALIKED \citep{zhao2023aliked} and the rotation-equivariant Steerers \citep{bokman2024steerers}, and with learned matchers such as SuperGlue \citep{sarlin2020superglue} and LightGlue \citep{lindenberger2023lightglue}. Sparse correspondences are confined to detectable keypoints and may leave large regions unconstrained.
Detector-free matchers such as LoFTR \citep{sun2021loftr}, and the dense RoMa \citep{edstedt2024roma} %
and RoMa v2 \citep{edstedt2025roma} %
predict correspondence fields without keypoint detection.
Dense correspondences cover both the interior and the borders of an image and could therefore provide the well-distributed points that RFM fitting requires. A benchmark is needed to establish whether this holds in practice.

\subsection{Reference-based geometric correction}
\label{sec:bg_earthmatch}

\subsubsection{Operational and co-registration approaches}
\label{sec:bg_op_and_co-reg}
Matching an image against an accurately georeferenced reference is a common way to correct satellite geometry. Sentinel-2 imagery itself is corrected with GCPs drawn from its Global Reference Image (GRI) \citep{copernicus_gri}. For imagery that is already map-projected, AROSICS estimates dense sub-pixel shifts by moving-window phase correlation and fits an affine transformation \citep{scheffler2017arosics}, %
and COSI-Corr couples orthorectification with subpixel correlation to refine the viewing geometry of a raw image against a reference orthoimage and DEM \citep{leprince2007automatic}. %
Sentinel-2 and COSI-Corr refine a physical sensor model, while AROSICS requires georeferenced inputs that already roughly match. %
For $\Phi$sat-2 L1 tiles, no sensor model is available, and the onboard geolocation is off by 5.6--35.9~km.

\subsubsection{Deep matching without a sensor model}
The closest analogue to the $\Phi$sat-2 setting is declassified imagery, whose footprints are kilometers off. \citet{ghuffar2022pipeline} match Corona KH-4 scans to PlanetScope and Landsat-7 references with SuperGlue, assign DEM heights to obtain GCPs, and use a coarse-to-fine search to overcome the initial offset. Automated pipelines for KH-9 Hexagon imagery follow similar ideas \citep{dehecq2020automated}. These works fit a rigorous camera model of a known instrument and evaluate a single matcher. 
Comparative evaluations of learned matchers on satellite imagery exist but address other tasks, such as multi-date stereo \citep{song2024deep} or coarse localization of astronaut photographs with a binary footprint criterion \citep{berton2024earthmatch}, and report no georeferencing error in meters.

\subsubsection{Gap addressed here} 
GeoRefiner builds on established components: terrain-dependent RFM fitting \citep{tao2001comprehensive}, automatic GCPs from matching against an orthoimage \citep{ijgi7060229} and DEM heights for matched points \citep{ghuffar2022pipeline}. Prior work, however, refines existing RPCs or fits the sensor model of a known camera \citep{grodecki2003block, aati2020optimization, dehecq2020automated}, and comparisons of learned matchers on satellite imagery report no georeferencing error in metres \citep{berton2024earthmatch, song2024deep}. For small-satellite products with kilometre-level errors and no RPCs or sensor model, it is therefore unclear what accuracy an RFM fitted from scratch against a free Sentinel-2 reference can reach and which matchers it requires.

\section{Methodology}
\label{sec:georef_procedure}

\begin{figure*}[!t]
\centering
\includegraphics[width=0.95\textwidth]{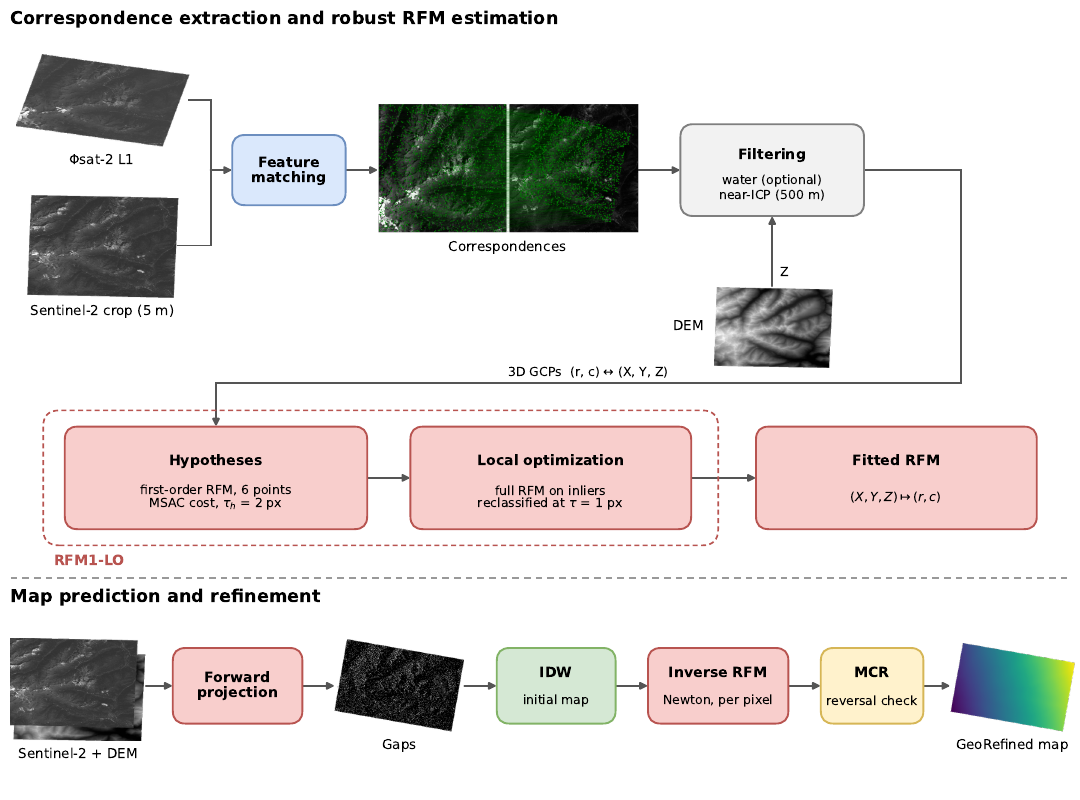}
\caption{Overview of GeoRefiner. "Gaps" shows a binary map with white dots representing pixels that the forward projection leaves without a value. "GeoRefined map" shows the predicted longitude, increasing from left to right. Latitude is predicted likewise.}
\label{fig:fit_pred_rfm}
\end{figure*}

GeoRefiner computes, for each target tile (here $\Phi$sat-2 L1), per-pixel latitude and longitude maps that replace the onboard geolocation with that of a well-georeferenced reference (here Sentinel-2 L1C), without altering the radiometry. It proceeds in five stages (Figures~\ref{fig:fit_pred_rfm} and~\ref{fig:s2_preprocessing}): reference preparation (Section~\ref{subsec:s2_prepr}); correspondence extraction and filtering (Section~\ref{sec:matching}); estimation of a 3D RFM (Section~\ref{sec:rfm}) with RFM1-LO (Section~\ref{sec:robust}); map prediction by forward projection and per-pixel inversion (Section~\ref{subsec:rfm_pred}); and monotonicity-constrained refinement (MCR; Section~\ref{sec:mcr}).

\subsection{Reference preparation}
\label{subsec:s2_prepr}

\begin{figure}[!t]
\centering
\includegraphics[width=6cm]{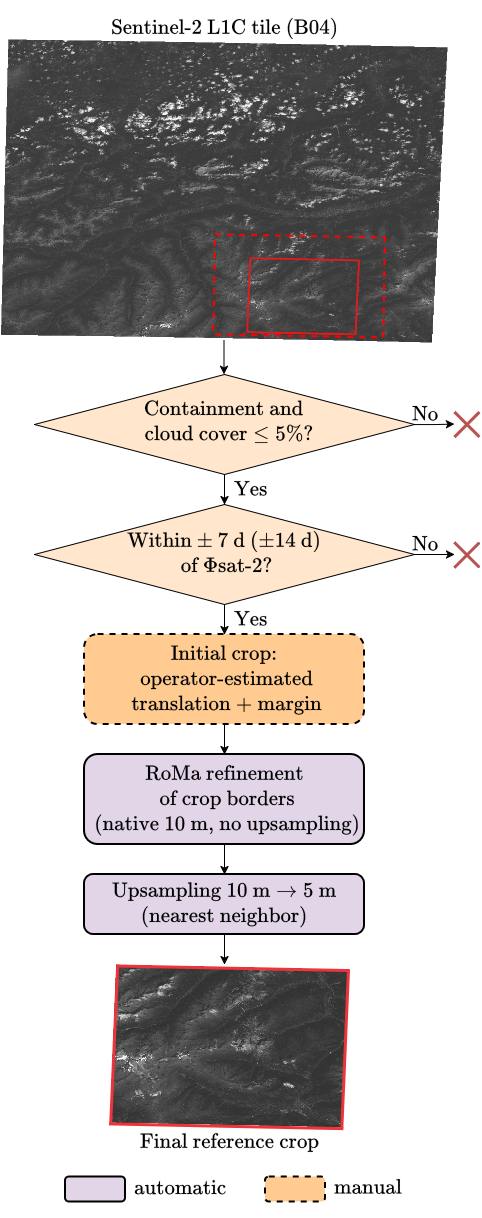}
\caption{Reference preprocessing. A Sentinel-2 tile is accepted if it
contains the target area, has $\leq$ 5\,\% cloud cover and was acquired within $\pm$7 days %
($\pm$14 days if no tile qualifies).
The operator-estimated initial crop (dashed red; the only manual step) is refined by RoMa to the final crop (solid red) and upsampled to\,5 m.}
\label{fig:s2_preprocessing}
\end{figure}

\paragraph{Selection} The Sentinel-2 reference must contain the target footprint, be acquired within $\pm$7 days of the target and have at most 5\,\% cloud cover; if no tile qualifies, the window is relaxed to $\pm$14 days. These thresholds limit land-cover and atmospheric differences that would introduce spurious correspondences. If one tile does not cover the footprint, adjacent tiles are mosaicked.

\paragraph{Cropping} A Sentinel-2 tile (about $100\times100$\,km) is far larger than a $\Phi$sat-2 footprint ($\approx 19.5\times19.5$\,km), so the reference is cropped in two steps (Figure~\ref{fig:s2_preprocessing}). First, an operator visually estimates the translation between the onboard footprint and the true scene location. The shifted footprint, expanded by a fixed margin, forms the initial crop. This kilometer-level estimate takes under two minutes per tile and involves no point measurements. Second, RoMa \citep{edstedt2024roma} matches the initial crop with the target, and each side of the crop is moved by the geodesic distance between the nearest matched reference keypoint and the corresponding border of the shifted footprint. The crop is computed once per tile and supplied unchanged to every matcher (Section~\ref{sec:benchmark}).

\paragraph{Upsampling} To reduce the factor-of-two resolution difference, which can impair matchers that are not scale invariant, the cropped references are upsampled from 10 to 5\,m by nearest-neighbour interpolation.

\subsection{Correspondence extraction}
\label{sec:matching}
A feature matcher establishes correspondences between the preprocessed reference and the target. No rotation is applied: every matcher receives the $\Phi$sat-2 tile in its L1 orientation, together with the north-up reference crop.
Matchers place pixel centers at different positions, so their keypoints are shifted by a matcher-specific offset of 0 to 0.5\,px, determined from each implementation and verified empirically, to a common convention with pixel centers at integer coordinates. Sub-pixel positions are kept, and the reference longitude, latitude and height $(X, Y, Z)$ are bilinearly interpolated at them from the pixel-center coordinates of the reference grid and from the Copernicus GLO-30 DEM (30\,m spacing) resampled onto that grid. Each match thus yields target image coordinates $(r, c)$ and an automatically retrieved 3D GCP $(X, Y, Z)$.

An optional filter discards correspondences on water, according to the land polygons \citep{osm_land_polygons}, because open water offers features that are unstable between acquisitions. Correspondences near the ICPs are also discarded (Section~\ref{sec:eval}).

\subsection{Rational function model}
\label{sec:rfm}

\paragraph{Formulation} 
Let $X$, $Y$ and $Z$ denote the reference longitude, latitude and height, and $r$, $c$ the row and column in the target image. The RFM maps normalized ground coordinates to image coordinates as
\begin{equation}
r_n = \frac{p_1(X_n,Y_n,Z_n)}{p_2(X_n,Y_n)}, \qquad
c_n = \frac{p_3(X_n,Y_n,Z_n)}{p_4(X_n,Y_n)},
\label{eq:rfm}
\end{equation}
where the numerators are third-order polynomials with 20 terms,
\begin{equation}
p(X,Y,Z) = \sum_{i+j+l \le 3} a_{ijl}\, X^i Y^j Z^l ,
\label{eq:poly}
\end{equation}
and the denominators keep only the ten terms with $l = 0$. Unlike the standard RFM \citep{tao2001comprehensive}, the denominators thus contain no height term: terrain parallax varies, to first order, linearly with height and is represented by the numerators, while ten coefficients per image coordinate are saved. Fixing the constant terms of the denominators to one leaves $n_f = 29$ free coefficients per image coordinate, against 39 for the full RFM \citep{kaichang2003rational}.

\paragraph{Normalization} Each coordinate is mapped to $[-1,1]$ with an offset and a scale \citep{tao2001comprehensive}, e.g.\ for longitude
\begin{equation}
X_n = \frac{X - X_{\mathrm{off}}}{X_{\mathrm{s}}}, \quad
X_{\mathrm{off}} = \frac{X_{\max} + X_{\min}}{2}, \quad
X_{\mathrm{s}} = \frac{X_{\max} - X_{\min}}{2}.
\label{eq:norm}
\end{equation}
\citet{akiki2021robust} take the extrema over a regular grid of fitting points covering the scene. Our correspondences cover it irregularly, so we take the extrema over the correspondences together with the domain in which the model is evaluated: the cropped reference grid for $X$ and $Y$, its DEM for $Z$, and the target image for $r$ and $c$. The height scale is bounded from below, $Z_{\mathrm{s}} = \max\{(Z_{\max} - Z_{\min})/2,\ 500\,\mathrm{m}\}$. Without this floor, a low-relief tile would span the same normalized height range as an Alpine one, and since the solver penalizes the coefficient norm (see below), height terms could absorb planimetric matching errors at little cost.

\paragraph{Fitting}\label{sec:rfm_fit} The coefficients of both image coordinates are estimated jointly with the regularized, iteratively reweighted least-squares method of \citet{akiki2021robust}, whose regularization parameter is selected by the L-curve. Omitted terms are removed by zeroing their columns in the design matrix. Besides the normalization, we add two numerical guards: denominators closer to zero than $10^{-12}$ are clamped to $\pm 10^{-12}$, and a pseudo-inverse replaces failed matrix inversions.

\subsection{Robust estimation (RFM1-LO)}
\label{sec:robust}
Matched correspondences contain outliers, so the solver is embedded in a RANSAC-type estimator \citep{fischler1981random}. Random samples for the full RFM are ineffective when outliers are frequent: a minimal sample of $n_f = 29$ correspondences is outlier-free with probability $w^{29}$, about $2 \times 10^{-9}$ for an inlier ratio $w = 0.5$. GeoRefiner therefore generates hypotheses with a first-order RFM, which needs six correspondences, and estimates the full RFM only by local optimization of the best hypothesis (RFM1-LO: first-order RFM hypotheses with local optimization).

\paragraph{Hypotheses} For each normalized image coordinate $u \in \{r_n, c_n\}$, the first-order RFM is
\begin{equation}
u = \frac{a_0 + a_1 X_n + a_2 Y_n + a_3 Z_n}{1 + b_1 X_n + b_2 Y_n}.
\label{eq:rfm1}
\end{equation}
Multiplied by its denominator, Eq.~\eqref{eq:rfm1} is linear in its six coefficients, which are solved by least squares from six randomly drawn correspondences, the same for both coordinates. A hypothesis is rejected if either denominator falls below 0.1 in absolute value on a $9 \times 9$ grid over $[-1,1]^2$. Otherwise, it is scored with the truncated quadratic (MSAC) cost \citep{torr2000mlesac} of the reprojection errors $e_i$ (pixels),
\begin{equation}
C = \sum_{i=1}^{M} \min(e_i, \tau_h)^2, \qquad \tau_h = 2\,\mathrm{px},
\label{eq:msac}
\end{equation}
a threshold looser than the final one because a first-order model cannot follow the higher-order distortion of the scene. The number of trials adapts to the inlier fraction $w$ of the best hypothesis so far,
\begin{equation}
N = \left\lceil \frac{\log(1 - p)}{\log(1 - w^6)} \right\rceil, \qquad p = 0.999,
\label{eq:trials}
\end{equation}
and is kept between 100 and 5,000.

\paragraph{Local optimization} The inliers of the best hypothesis ($e_i < \tau_h$) initialize local optimization \citep{chum2003locally}: the full RFM is fitted to the current inliers and all correspondences are reclassified at $\tau = 1$\,px ($\approx 4.75$\,m), until the inlier set no longer changes or for at most ten rounds. If a reclassification yields fewer than $n_f + 10$ inliers, the previous model is kept. A run fails if the best hypothesis has fewer than $n_f + 10$ inliers.

\subsection{Map prediction and inverse refinement}
\label{subsec:rfm_pred}

The fitted RFM projects every pixel of the reference grid, whose longitude, latitude and DEM height are known. Each target pixel receives the coordinates of the reference pixel projecting into it, and pixels that receive none are filled by inverse distance weighting \citep{shepard1968two} of the 12 nearest assigned pixels. This forward map is only an initial estimate: each value is a reference pixel center up to half a pixel from the ground point that actually projects onto the target pixel center, which adds about 1.9\,m RMS of quantization.

The map is therefore refined by inverting the RFM. For each target pixel center $(r, c)$, Newton iterations solve
\begin{equation}
\mathrm{RFM}\bigl(X(x,y),\, Y(x,y),\, Z(x,y)\bigr) = (r, c)
\label{eq:inverse}
\end{equation}
for the continuous position $(x, y)$ on the reference grid, where $X$, $Y$ and $Z$ are bilinear samples of the grid coordinates and the DEM. The Jacobian is estimated by finite differences (0.5\,px), steps are limited to 5\,px, and at most eight iterations are run from the initial map. A pixel is accepted if its projection lies within 0.1\,px of the pixel center and its position inside the reference crop; otherwise it keeps its initial value.

\subsection{Monotonicity-constrained refinement (MCR)}
\label{sec:mcr}
A $\Phi$sat-2 tile covers about $19.5 \times 19.5$\,km and is acquired within seconds, so its latitude and longitude each increase monotonically along a fixed image direction. A coordinate reversal along that direction therefore marks a defect of the fitted RFM, typically where clustered correspondences constrain it weakly. Monotonicity-constrained refinement (MCR) detects such reversals and replaces them with a smooth trend, using parameters fixed across scenes.

For each map $k \in \{\varphi, \lambda\}$, a quadratic baseline $\hat{B}_k$ in centered image coordinates is fitted with Tukey's biweight loss \citep{beaton1974fitting} to a 10\,px grid inside the convex hull of the final inliers. Its linear coefficients give the direction of increase $\hat{\mathbf{u}}_k$ at the image center, and its robust residual scale $\hat\sigma_k$ \citep{maronna2019robust} measures the noise. The directional derivative $D_k$ along $\hat{\mathbf{u}}_k$ is estimated by central differences with step $\Delta u = 3$\,px, and pixels where
\begin{equation}
D_k(x, y) < -\eta_k, \qquad \eta_k = 3\,\hat{\sigma}_k / \Delta u,
\label{eq:mcr-mask}
\end{equation}
in either map form the defect mask $\mathcal{M}$. The mask is dilated by 8\,px (city-block distance) to cover the flanks of each defect, and both maps are replaced by $\hat{B}_k$ inside it. Pixels outside the mask keep their values, so a map with $\mathcal{M} = \emptyset$ is unchanged. By construction, perturbations that bias the field without reversing it are not flagged.

\section{Data}
\label{sec:data_basis}
\begin{figure*}[t] \centering %
\begin{subfigure}{0.23\textwidth} 
\includegraphics[width=\linewidth]{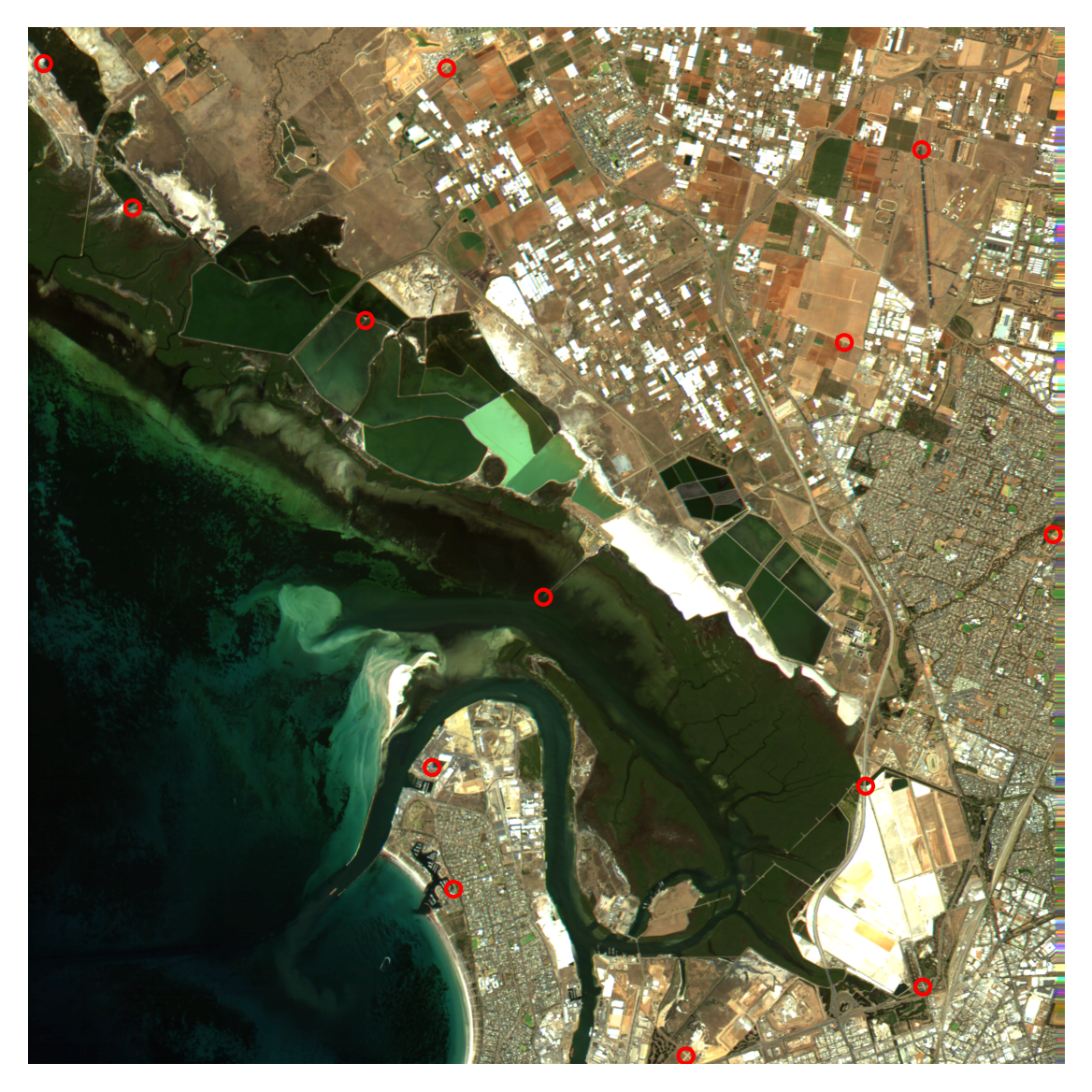} \caption{Adelaide} 
\label{fig:5a} 
\end{subfigure} 
\begin{subfigure}{0.23\textwidth} 
\includegraphics[width=\linewidth]{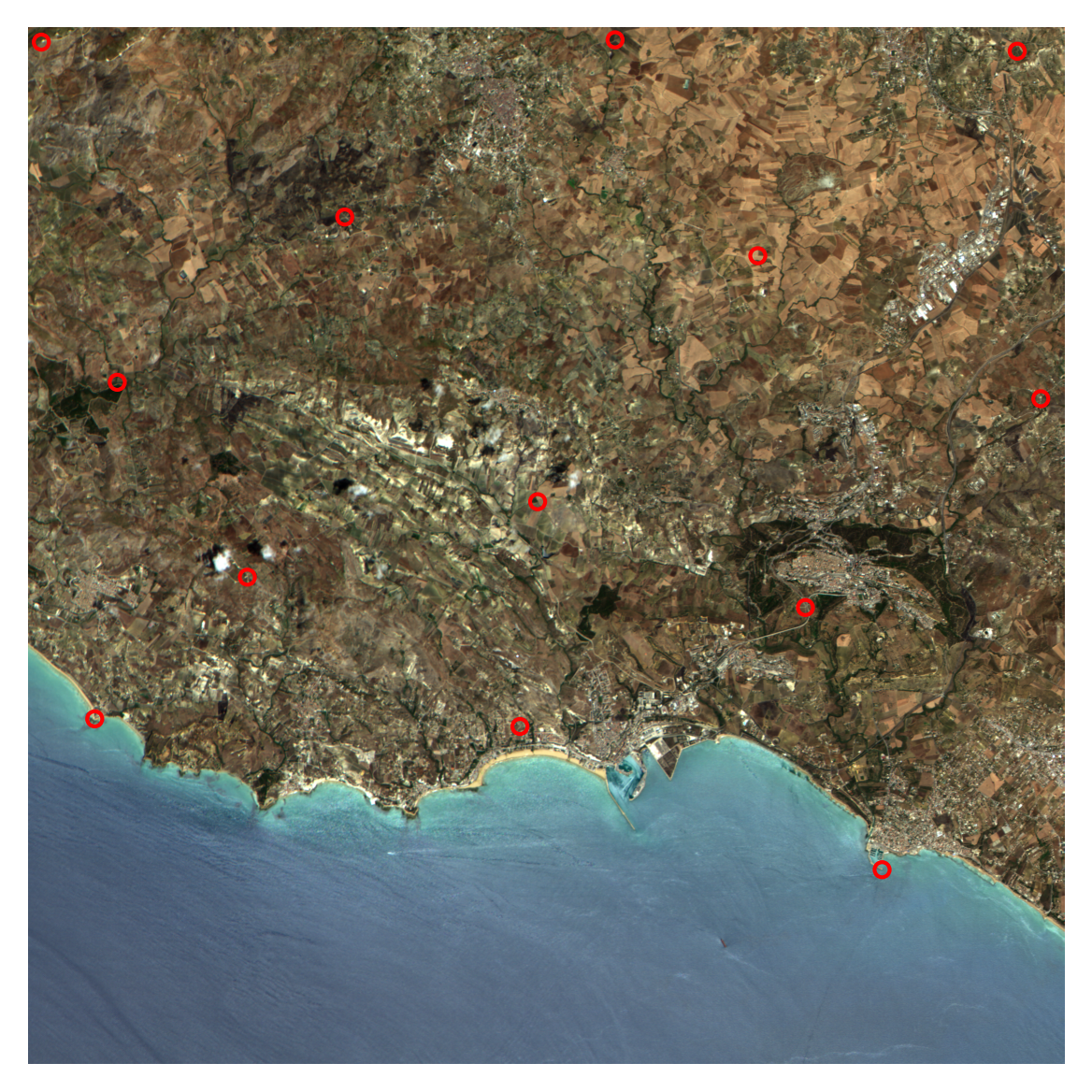} \caption{Agrigento} 
\label{fig:5b} 
\end{subfigure} 
\begin{subfigure}{0.23\textwidth} 
\includegraphics[width=\linewidth]{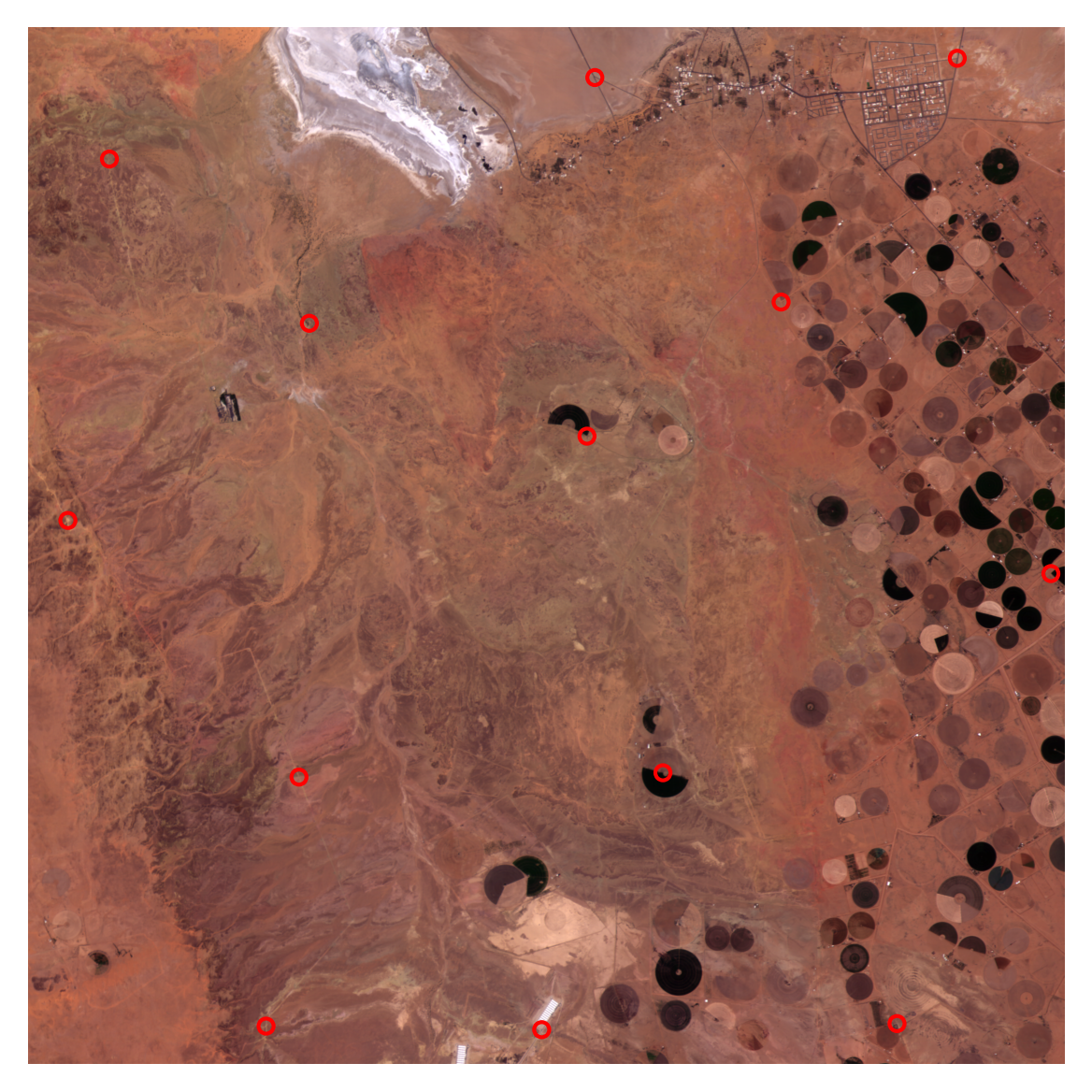} 
\caption{Baqaa} 
\label{fig:5c} 
\end{subfigure} 
\begin{subfigure}{0.23\textwidth} 
\includegraphics[width=\linewidth]{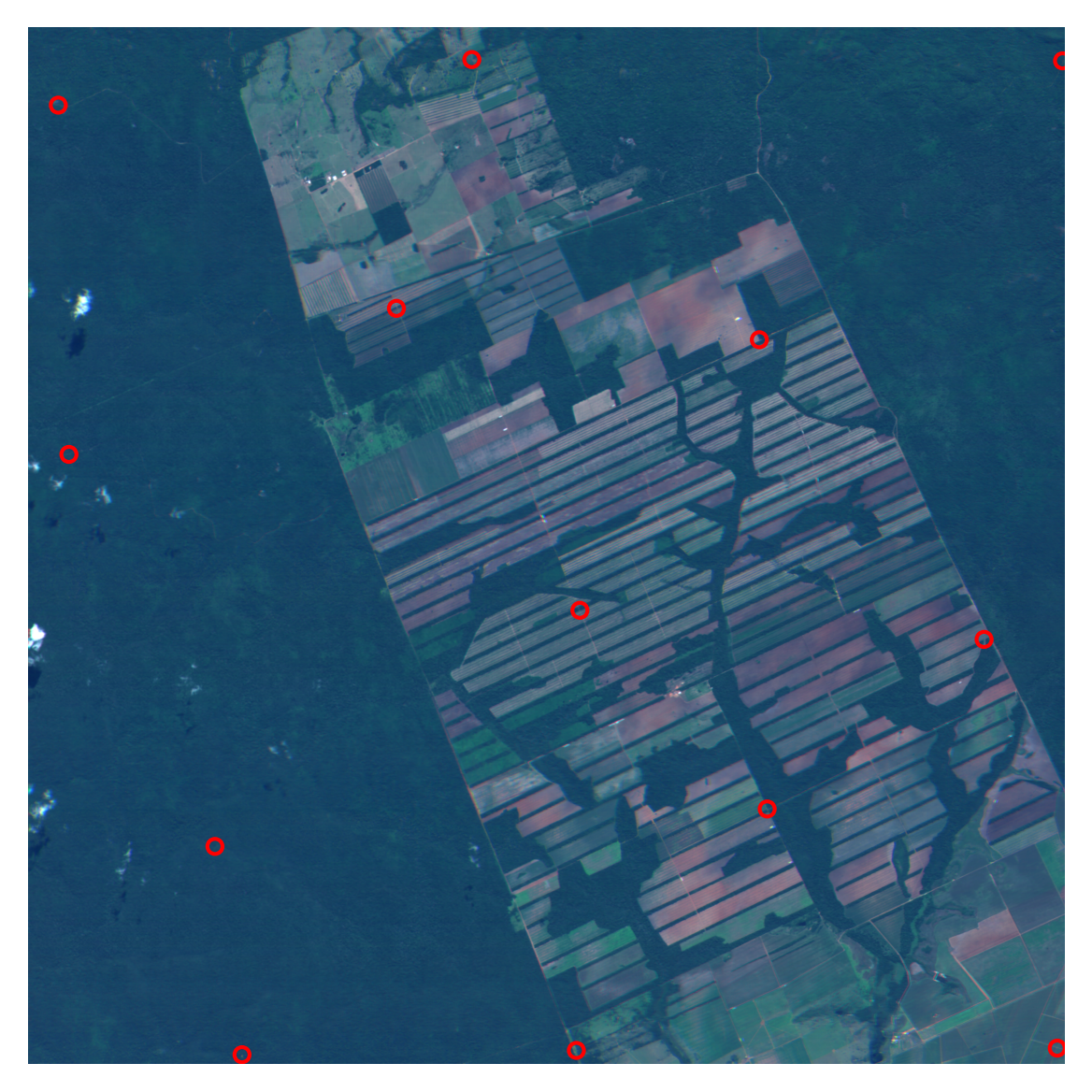} 
\caption{Bolivia} 
\label{fig:5d} 
\end{subfigure} 
\vspace{0.5em} %
\begin{subfigure}{0.23\textwidth} 
\includegraphics[width=\linewidth]{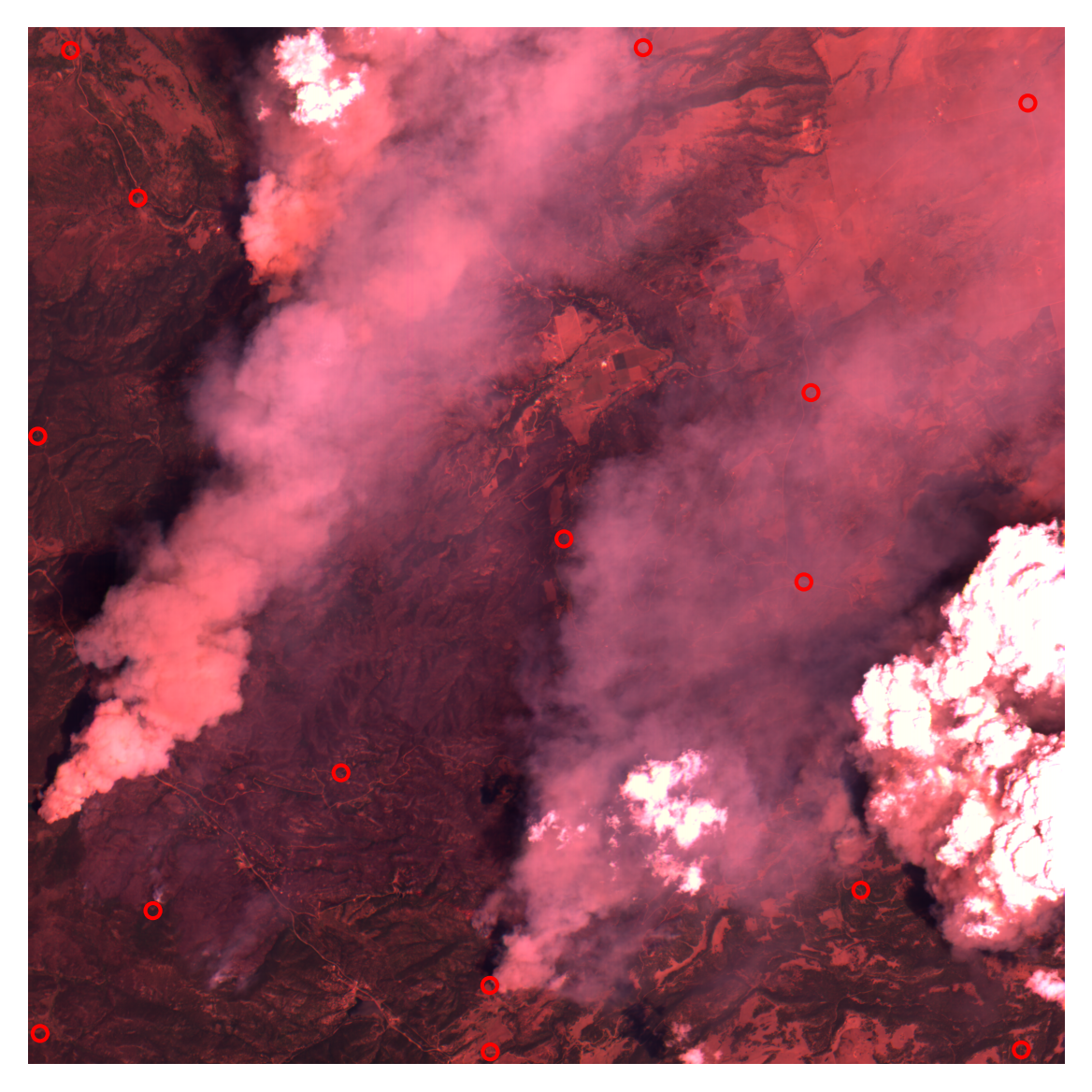} 
\caption{Colorado} 
\label{fig:5g}
\end{subfigure} 
\begin{subfigure}{0.23\textwidth} 
\includegraphics[width=\linewidth]{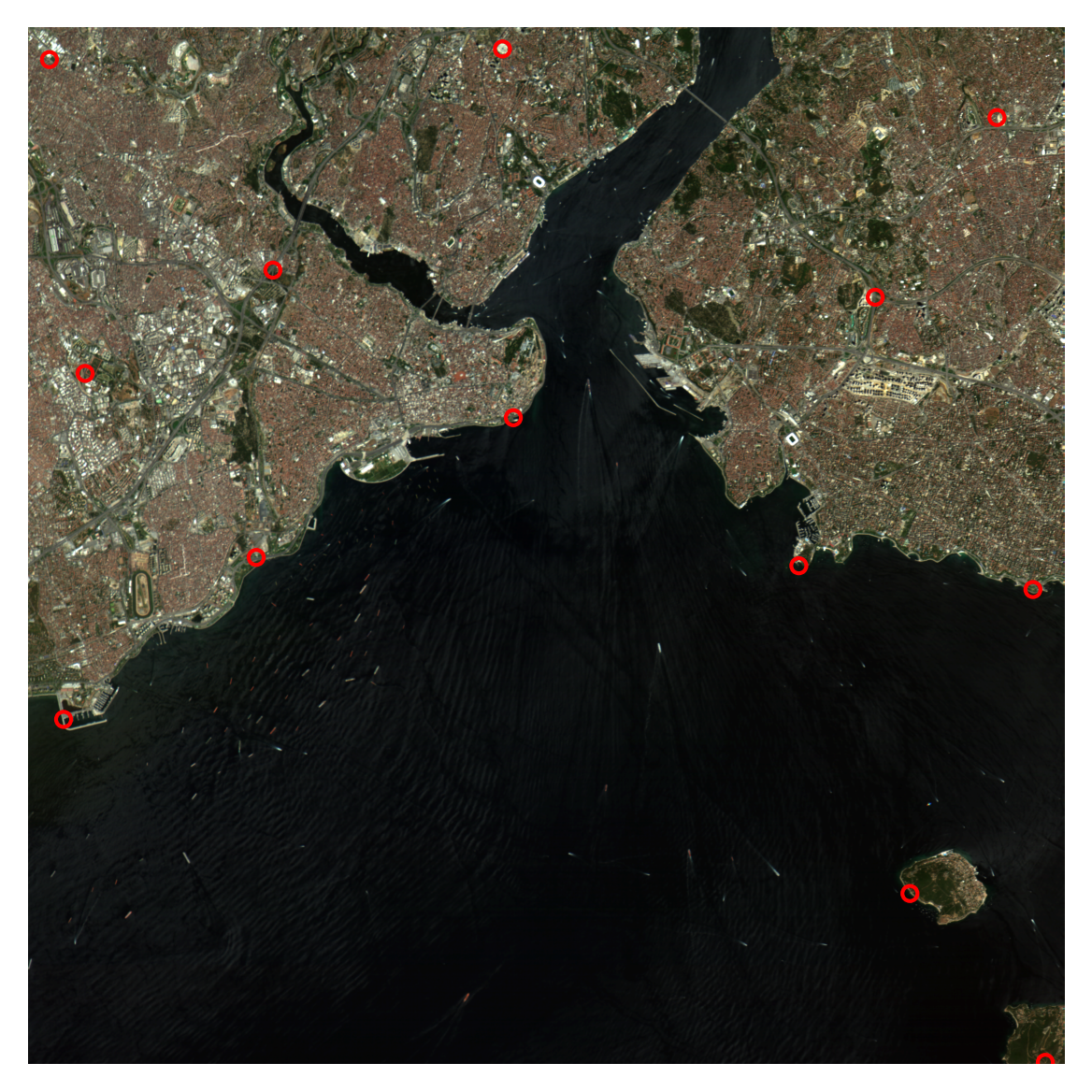} \caption{Istanbul} 
\label{fig:5e} 
\end{subfigure} 
\begin{subfigure}{0.23\textwidth} 
\includegraphics[width=\linewidth]{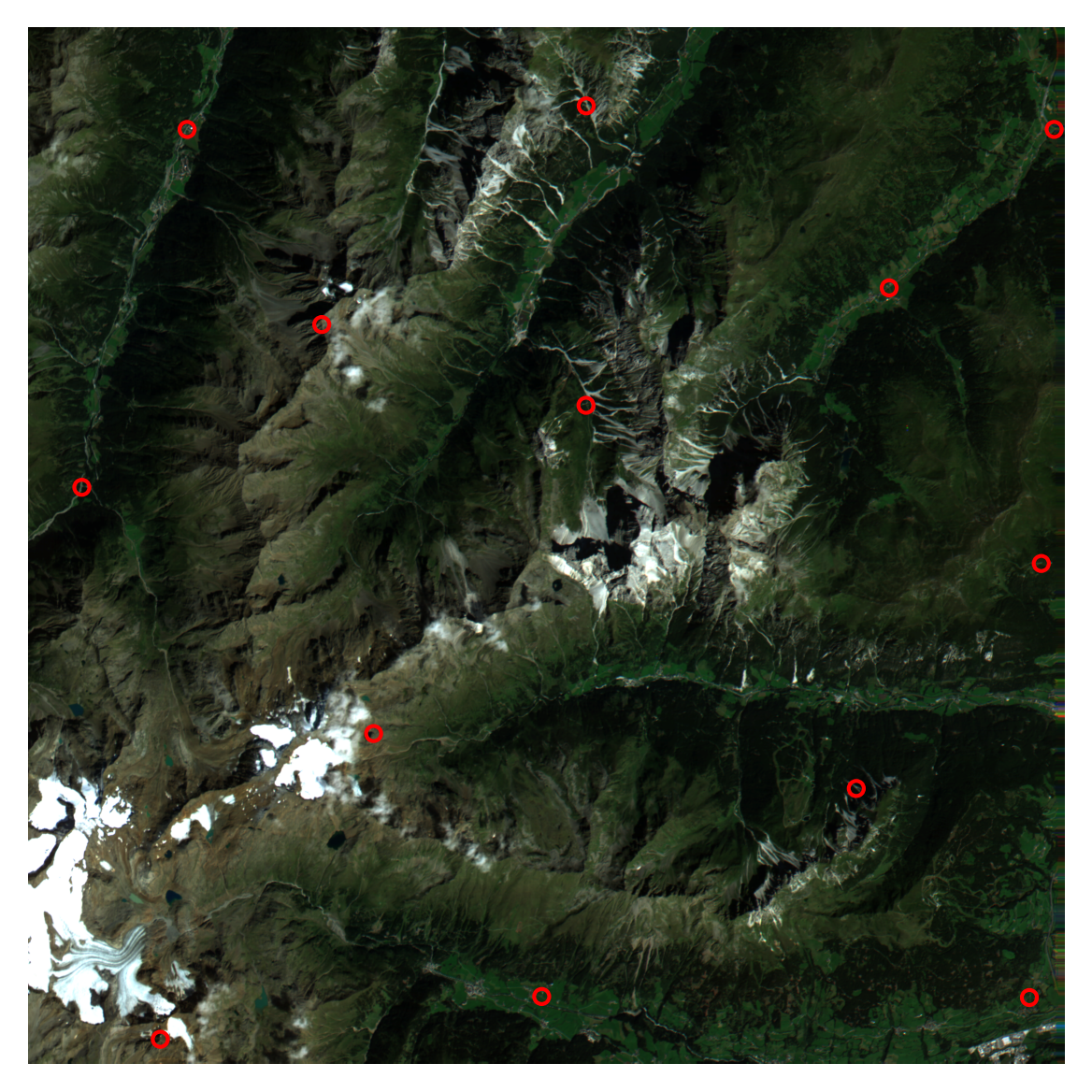} 
\caption{Vipiteno} 
\label{fig:5f} 
\end{subfigure} 
\caption{The seven $\Phi$sat-2 tiles (RGB). Red circles mark the ICPs used for evaluation.} 
\label{fig:five_sites_rgb_viz} 
\end{figure*}

This section describes the evaluation sites and the data used to test GeoRefiner. %
Seven $\Phi$sat-2 L1 tiles span diverse terrain
(Figure~\ref{fig:five_sites_rgb_viz}):
\begin{itemize}
\item Adelaide (Australia): coastal and urban, elevation $-7$--35\,m;
\item Agrigento (Sicily, Italy): coastal and hilly, $-1$--668\,m;
\item Baqaa (Saudi Arabia): desert and irrigated agriculture, 675--884\,m;
\item Bolivia: lowland forest and agriculture, 328--532\,m;
\item Colorado (USA): mountainous, with wildfire smoke and cloud, 1,732--3,559\,m;
\item Istanbul (Turkey): urban and coastal, $-14$--268\,m;
\item Vipiteno (South Tyrol, Italy): Alpine, 941--3,401\,m.
\end{itemize}
Elevation ranges are computed from the
preprocessed DEM (Section~\ref{sec:matching}) inside each GeoRefined footprint. Pre-correction errors are shown in Figure~\ref{fig:bars_chart_pre_post_georef_err}, and tile identifiers and acquisition dates are listed in Table~S1. The relaxed reference window (Section~\ref{subsec:s2_prepr}) was needed for Colorado and Vipiteno (13 days each), and for Colorado two adjacent Sentinel-2 tiles were mosaicked.

Targets are non-orthorectified $\Phi$sat-2 L1 tiles. We use band 3 (4.75\,m; central wavelength 662\,nm, FWHM 23\,nm; \citet{melega2025orbit}), whose response closely matches that of Sentinel-2 B04 (10\,m; 665\,nm, 30\,nm), to maximize cross-sensor compatibility. All eight $\Phi$sat-2 bands are co-registered onboard to a common grid, so the correction applies to the whole multispectral tile.

References are Sentinel-2 L1C orthorectified top-of-atmosphere products, with global coverage. Products refined against the Global Reference Image (GRI) had a measured absolute geolocation better than 7\,m at 95\% confidence in 2025 (6.6--7.3\,m for Sentinel-2A, B and C; \citet{optmpc2026apr}), consistent with earlier validation \citep{gascon2017copernicus}. All seven references are refined products. Only B04 is used, as Sentinel-2's own geometric refinement is anchored to it \citep{copernicus_gri}. Heights come from the globally available Copernicus GLO-30 DEM \citep{dem_2022}.

\section{Experimental Design}
\label{sec:experiments}

GeoRefiner is evaluated with a fixed protocol (Section~\ref{sec:eval}) in a benchmark of nine matchers (Section~\ref{sec:benchmark}) and five ablations (Section~\ref{sec:ablation}). Table~\ref{tab:config} summarizes the default configuration.

\begin{table}[t]
\centering
\caption{Default configuration and the alternatives compared in the ablations. $n_f$: free coefficients per image coordinate; a run requires $n_f + 10$ inliers.}
\label{tab:config}
\small
\begin{tabular}{@{}lll@{}}
\toprule
Component & Default & Ablation \\
\midrule
Robust estimation & RFM1-LO (Sec.~\ref{sec:robust}) & FR-count, FR-LO \\
Correspondence heights & DEM (Sec.~\ref{sec:matching}) & $h = 0$ \\
Heights in denominators & no ($n_f = 29$) & yes ($n_f = 39$) \\
Water filter (optional) & on (Sec.~\ref{sec:matching}) & off \\
MCR & on (Sec.~\ref{sec:mcr}) & off \\
Reference upsampling & nearest-neighbour & -- \\
Matcher hyperparameters & default & -- \\
\bottomrule
\end{tabular}
\end{table}

\subsection{Evaluation Protocol}
\label{sec:eval}

Error relative to Sentinel-2 is assessed at independent check points (ICPs), manually identified on each target and its reference as high-contrast landmarks unchanged between acquisitions. Each tile has 13 ICPs in a quasi-regular layout covering the four quadrants, the center and four border zones (Figure~S1), relocated to the nearest land near large water bodies. Colorado has two additional ICPs near visible wildfire sources. Correspondences within 500\,m of an ICP are discarded before fitting.

The latitude and longitude maps are bilinearly interpolated at the sub-pixel target position of each ICP $j$, and $e_j$ is the geodesic distance between the predicted coordinate and the ICP's reference position:
\begin{equation}
\mathrm{RMSE} = \sqrt{\frac{1}{N}\sum_{j=1}^{N} e_j^{2}} .
\label{eq:rmse}
\end{equation}
Reading the map at the pixel containing the ICP instead adds about 1.9\,m RMS of quantization (whole-pixel RMSE in Table~S2). The pre-correction RMSE applies Eq.~\eqref{eq:rmse} to the onboard georeferencing. Because ICP positions come from the reference, the RMSE measures agreement with Sentinel-2.

Each configuration is run with five seeds, which fix the matcher's random sampling where applicable and the robust-estimation draws. We report the mean and standard deviation over the seeds; a run with fewer than $n_f + 10$ inliers fails, and cells where only some seeds succeed are marked. Two diagnostics are recorded per run: the fraction of pixels flagged by MCR, $|\mathcal{M}|/(WH)$, and an effective viewing angle derived from the fitted RFM,
\begin{equation}
\hat{\theta}_v = \arctan\!\left( g \, \lVert \Delta(\hat{r}, \hat{c}) \rVert / \Delta Z \right),
\label{eq:viewangle}
\end{equation}
where $\Delta(\hat{r}, \hat{c})$ is the change in the image position projected by the fitted RFM when a ground point at the median longitude, latitude and height of the reference grid is raised by $\Delta Z = 10$\,m, and $g = 4.75$\,m is the $\Phi$sat-2 GSD. Since relief displacement equals $\Delta Z \tan\theta_v$, Eq.~\eqref{eq:viewangle} estimates the viewing angle, which the L1 metadata lack. It is meaningful only where relief constrains the height terms.

\subsection{Feature Matcher Benchmark}
\label{sec:benchmark}

The benchmark comprises the matchers evaluated in EarthMatch \citep{berton2024earthmatch} whose maximum per-scene localization success rate exceeds 80\,\%: the sparse SIFT with nearest-neighbour matching (SIFT+NN), SIFT+LightGlue (SIFT+LG), SuperPoint+SuperGlue (SP+SG), SuperPoint+LightGlue (SP+LG), DoG-HardNet+LightGlue (DoGHN+LG), ALIKED+LightGlue (ALIKED+LG) and Steerers, and the dense RoMa and RoMa~v2. Patch2Pix+SuperGlue \citep{zhou2021patch2pix} and LoFTR \citep{sun2021loftr} were excluded because they exceed the available GPU memory at the full $\Phi$sat-2 tile size ($4096 \times 4096$ pixels). All matchers use default hyperparameters and receive identical inputs.

\subsection{Ablation Studies}
\label{sec:ablation}

Five ablations vary one component (Table~\ref{tab:config}), for all matchers and tiles unless stated otherwise.

\textit{(i) Robust estimation.} RFM1-LO is compared with two variants that generate candidates by fitting the full RFM to minimal samples of $n_f$ correspondences, with trials from Eq.~\eqref{eq:trials} using $w^{n_f}$, capped at 2,000, and the same denominator check on a 20-pixel subgrid of the reference. \textit{FR-count} follows classical RANSAC \citep{fischler1981random}: each candidate counts its inliers at its own threshold, raised from 1\,px in 1\,px steps up to 10\,px until it reaches $n_f + 10$, and the RFM is re-estimated on the inliers of the candidate with the most. \textit{FR-LO} raises the threshold jointly for all candidates, selects the lowest MSAC cost and refines the winner by local optimization, repeated at 1\,px if the threshold was higher. FR-LO thus differs from RFM1-LO only in its hypotheses.

\textit{(ii) DEM integration.} All heights are set to zero ($Z_{\mathrm{off}} = 0$, $Z_{\mathrm{s}} = 1$), so all height terms vanish and $n_f = 19$.

\textit{(iii) Height terms in the denominators.} The full third-order RFM ($n_f = 39$) replaces the height-free denominators.

\textit{(iv) Water filter.} Correspondences on water are retained.

\textit{(v) MCR.} MCR is disabled for the matcher--site pairs in which it flags pixels in at least one seed. Elsewhere, it leaves the maps unchanged by construction.

\section{Results}
\label{sec:results}

\subsection{Overall Georeferencing Improvement}
\label{sec:overall}

\begin{figure}[h]
\centering
\includegraphics[width=9cm]{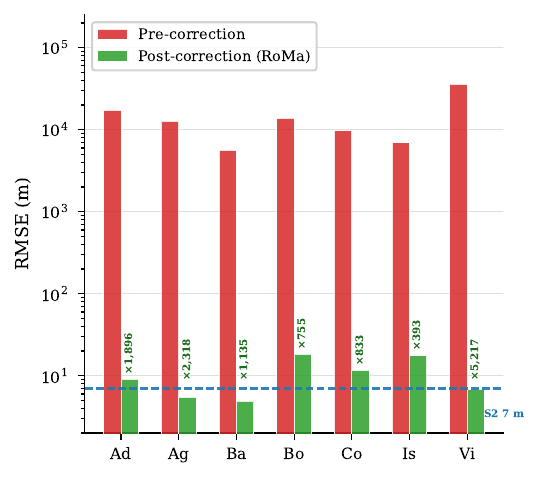}
\caption{RMSE before correction (onboard geolocation) and after correction (RoMa, default configuration) per site, on a log scale. Labels give the reduction factor. The dashed line marks the absolute geolocation accuracy of refined Sentinel-2 L1C products.}
\label{fig:bars_chart_pre_post_georef_err}
\end{figure}

Pre-correction RMSE ranges from 5,597\,m (Baqaa) to 35,854\,m (Vipiteno; Figure~\ref{fig:bars_chart_pre_post_georef_err}). With RoMa and the default configuration, GeoRefiner reduces these to 4.93--18.36\,m (mean 10.57\,m; Table~\ref{tab:roma_ablation}), reduction factors of 393--5,217.

The RMSE is at most 6.9\,m (1.5 pixels) at Agrigento, Baqaa and Vipiteno, with seed standard deviations of at most 0.26\,m. It is 9.1\,m at Adelaide and 11.7\,m at Colorado, which alone combines target smoke and cloud, a 13-day reference gap during an active fire and a two-tile reference mosaic. At Istanbul (17.6\,m), three seeds give 5.5--5.7\,m and two give 33.4 and 37.8\,m, almost entirely because of one ICP at the bottom image border (CP12, Figure~S1; 115--130\,m). At Bolivia (18.4\,m), the error is spread over all ICPs and varies between seeds (14.0--26.2\,m). The sub-pixel RMSE differs from the whole-pixel one by at most 0.8\,m (Table~S2). The inverse refinement (Section~\ref{subsec:rfm_pred}) converges at every pixel in all RoMa and RoMa~v2 runs, and at 99.3\,\% of the pixels on average across matchers.

\subsection{Feature Matcher Benchmark}
\label{res:feat_matchers_bench}

\begin{figure*}[h]
\centering
\includegraphics[width=18cm]{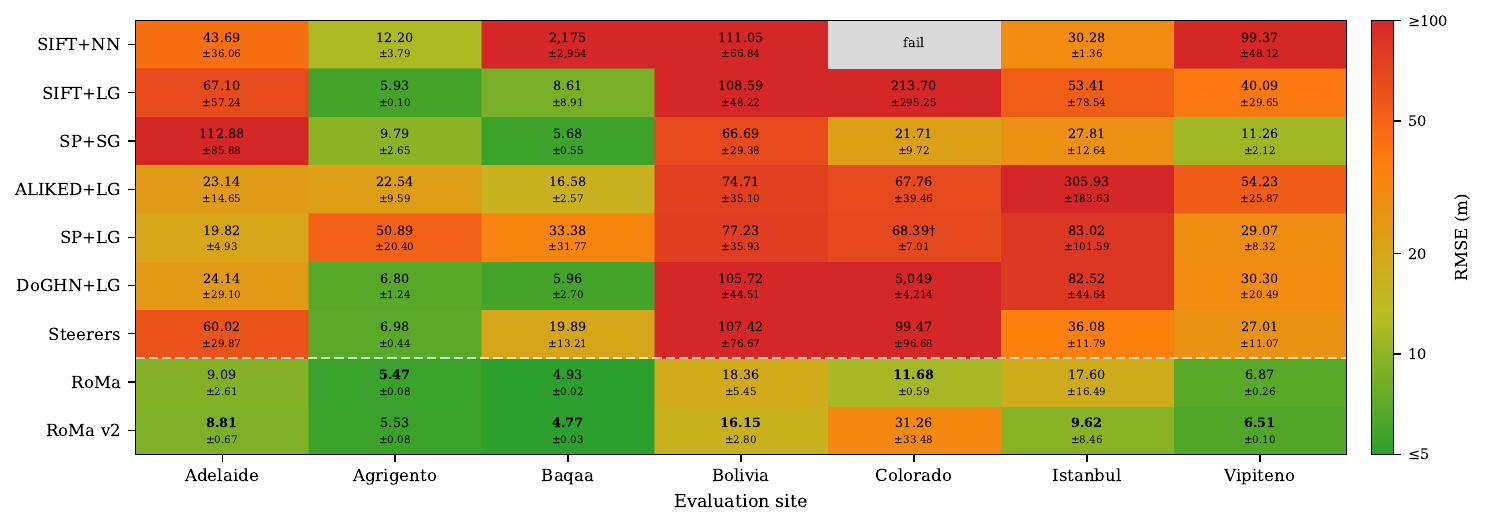}
\caption{RMSE (m, mean $\pm$ s.d.\ over five seeds) of the nine matchers under the default configuration. Bold = best per site. Color: log-scale error. Dashed line: separates sparse and dense matchers. Fail: no seed reached 39 inliers. $\dagger$: only some seeds succeeded.}
\label{fig:heatmap_matchers_dem_bl}
\end{figure*}

No sparse matcher performs consistently (Figure~\ref{fig:heatmap_matchers_dem_bl}): each exceeds 80\,m on at least one site, none stays below 25\,m on more than four, and all exceed 66\,m at Bolivia. Only at Agrigento and Baqaa does the best sparse matcher come within 1\,m of the best dense one. SIFT+NN (51 correspondences) fails at Colorado in every seed, and SP+LG in three.

RoMa~v2 is the most accurate matcher at five sites and RoMa at Agrigento and Colorado; at Adelaide, Agrigento, Baqaa and Vipiteno they differ by at most 0.4\,m. RoMa~v2, however, reaches $31.26 \pm 33.48$\,m at Colorado, where two seeds exceed 40\,m. RoMa is the only matcher below 19\,m at every site and has the lowest mean (10.57\,m, against 11.81\,m for RoMa~v2).

\subsection{Ablation Studies}
\label{res:abl_studies}

\begin{figure*}[t]
\centering
\includegraphics[width=\textwidth]{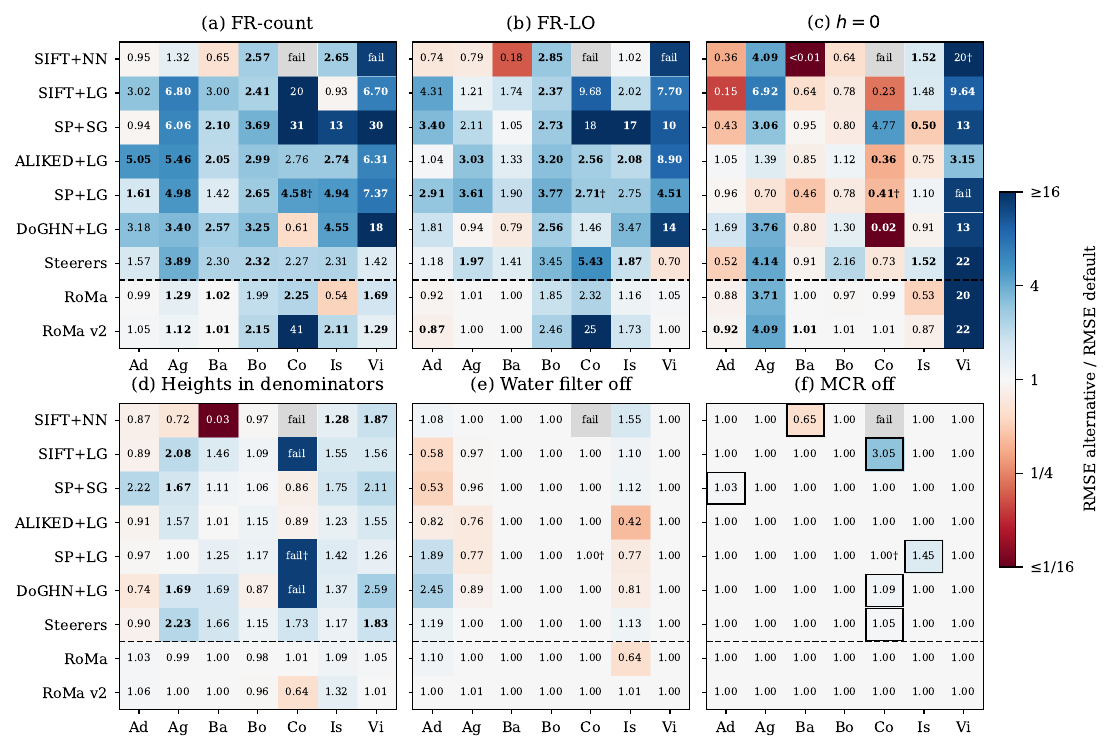}
\caption{Ratio of the RMSE of each alternative to that of the default: (a) FR-count; (b) FR-LO; (c) $h = 0$; (d) height terms in the denominators; (e) water filter off; (f) MCR off; outlined: pairs whose RMSE changes, identical elsewhere. Blue: the default reduces the error; red: it increases it (log scale). Bold: the difference exceeds the larger seed standard deviation. "fail": no seed fitted, in both configurations (gray) or only in the alternative (blue) or the default (red). $\dagger$: only some seeds succeeded. Sites: Adelaide (Ad), Agrigento (Ag), Baqaa (Ba), Bolivia (Bo), Colorado (Co), Istanbul (Is), Vipiteno (Vi).}
\label{fig:ablation_ratios}
\end{figure*}

Table~\ref{tab:roma_ablation} reports RoMa in each configuration, and Figure~\ref{fig:ablation_ratios} the ratio of the RMSE of each alternative to that of the default for all matchers (absolute values in Tables~S3--S7). A difference is called significant when it exceeds the larger of the two seed standard deviations.

\begin{table*}[t]
\centering
\caption{RMSE (m, mean $\pm$ s.d.\ over five seeds) of RoMa per configuration. The first row is the default; each other row changes one component. Mean and Max over the seven sites.}
\label{tab:roma_ablation}
\scriptsize
\setlength{\tabcolsep}{3pt}
\begin{tabular}{@{}l rrrrrrr rr@{}}
\toprule
Configuration & Adelaide & Agrigento & Baqaa & Bolivia & Colorado & Istanbul & Vipiteno & Mean & Max \\
\midrule
Default (RFM1-LO) & $9.09 \pm 2.61$ & $5.47 \pm 0.08$ & $4.93 \pm 0.02$ & $18.36 \pm 5.45$ & $11.68 \pm 0.59$ & $17.60 \pm 16.49$ & $6.87 \pm 0.26$ & 10.57 & 18.36 \\
\midrule
FR-count & $9.03 \pm 1.57$ & $7.07 \pm 0.97$ & $5.02 \pm 0.08$ & $36.61 \pm 23.10$ & $26.22 \pm 14.27$ & $9.47 \pm 5.43$ & $11.63 \pm 4.29$ & 15.01 & 36.61 \\
FR-LO & $8.34 \pm 1.67$ & $5.55 \pm 0.15$ & $4.93 \pm 0.02$ & $33.98 \pm 17.10$ & $27.09 \pm 16.91$ & $20.38 \pm 14.31$ & $7.24 \pm 0.85$ & 15.36 & 33.98 \\
$h = 0$ & $8.03 \pm 1.24$ & $20.32 \pm 1.23$ & $4.92 \pm 0.02$ & $17.90 \pm 2.86$ & $11.52 \pm 1.00$ & $9.34 \pm 8.75$ & $136.13 \pm 9.12$ & 29.74 & 136.13 \\
Heights in denominators & $9.32 \pm 2.39$ & $5.43 \pm 0.21$ & $4.95 \pm 0.03$ & $17.99 \pm 5.44$ & $11.81 \pm 1.48$ & $19.24 \pm 18.98$ & $7.22 \pm 0.55$ & 10.85 & 19.24 \\
Water filter off & $10.04 \pm 3.34$ & $5.46 \pm 0.08$ & $4.93 \pm 0.02$ & $18.36 \pm 5.45$ & $11.68 \pm 0.59$ & $11.23 \pm 12.48$ & $6.87 \pm 0.26$ & 9.80 & 18.36 \\
\bottomrule
\end{tabular}
\end{table*}

\subsubsection{Robust estimation}
\label{res:abl_ransac}

RFM1-LO gives RoMa the lowest mean RMSE of the three strategies (10.57\,m, against 15.01\,m for FR-count and 15.36\,m for FR-LO) and halves its worst-site error. The gain comes from Bolivia and Colorado (1.8- to 2.3-fold against both variants) and Vipiteno (1.7-fold against FR-count); elsewhere the strategies differ by at most 1.6\,m, except Istanbul, where FR-count is lower within the seed spread. For RoMa~v2 at Colorado, the full-RFM variants reach 1,283\,m (FR-count) and 788\,m (FR-LO), against 31\,m, as the denominator check rejects a median of 1,997 of 2,000 candidates per seed.

Across matchers (Figure~\ref{fig:ablation_ratios}a,b), RFM1-LO lowers the RMSE in 54 of 61 pairs against FR-count (39 significantly, none significantly higher) and in 49 of 61 against FR-LO (22 significantly, one significant increase). RFM1-LO is also cheaper: its hypothesis search takes at most 3\,s per run, against medians of 77--79\,s for the full-RFM candidates.

\subsubsection{DEM integration}
\label{res:abl_dem}

The DEM reduces RoMa's RMSE 19.8-fold at Vipiteno (136.13 to 6.87\,m) and 3.7-fold at Agrigento (20.32 to 5.47\,m); elsewhere the difference is not significant. Across matchers (Figure~\ref{fig:ablation_ratios}c), it helps every fitted matcher at Vipiteno (3.2- to 22.0-fold; SP+LG fails in every seed with $h = 0$) and eight of nine at Agrigento. Elsewhere its effect is matcher-dependent: 14 of the 17 significant reductions are at these two sites, and the five significant increases occur at Colorado (three), Istanbul and Adelaide.

The viewing angles of the fitted RFMs follow the same pattern. With RoMa, $\hat{\theta}_v$ is 11.7$^\circ$ at Vipiteno (10.8--12.3$^\circ$ across all matchers) and 12.2$^\circ$ at Agrigento, but 2.2$^\circ$ at Colorado (1.1--3.6$^\circ$ across seeds), 3.0$^\circ$ at Baqaa and 0.9$^\circ$ at Istanbul. At low-relief Adelaide and Bolivia it is unstable (3.8--65.6$^\circ$ and 7.4--20.7$^\circ$).

\subsubsection{Height terms in the denominators}
\label{res:abl_den}

Adding height terms to the denominators changes RoMa's RMSE by at most 9\,\% at every site. Across matchers (Figure~\ref{fig:ablation_ratios}d), the RMSE is lower without them in 42 of 59 pairs, and all seven significant differences favor the default, six of them at the high-parallax sites Agrigento and Vipiteno. Because the full RFM requires 49 inliers, SIFT+LG, SP+LG and DoGHN+LG (94--447 correspondences at Colorado) fail there in every seed. Of the 295 runs fitted in both configurations, MCR flags reversals in 49 with denominator height terms and in 19 without.

\subsubsection{Water filter}
\label{res:abl_water}

The water filter changes results only at the three coastal sites (Figure~\ref{fig:ablation_ratios}e). RoMa~v2 places 26--56\,\% of its correspondences there on water, against 0.6--14\,\% for RoMa and at most 17\,\% for the sparse matchers (Table~S8, Figure~S2). Across all matchers, the filter lowers the RMSE in 11 of the 27 coastal pairs and raises it in 14, none significantly, and per run it lowers it in 66 and raises it in 55 of 135.

\subsubsection{MCR}
\label{res:abl_mcr}

Under the default configuration, MCR flags no pixel in any of the 70 RoMa and RoMa~v2 runs, and flags pixels in 29 of 307 runs overall, all from sparse matchers (Figure~\ref{fig:ablation_ratios}f; seed-level results in Table~S9). Disabling it leaves the RFM unchanged, so only these runs can differ.
The RMSE changes in the 18 runs with at least 0.24\,\% of the pixels flagged. MCR lowers it in 15 of these runs, by a median of 37\,\% (1--95\,\%), and the mean over seeds in five of the six pairs concerned; it raises it in three runs, all SIFT+NN at Baqaa (at most from 1,363 to 5,523\,m). Most improved runs remain unusable, e.g.\ SIFT+LG at Colorado (2,759 to 738\,m); only two SIFT+NN runs at Baqaa fall to usable errors (232 to 11\,m and 271 to 34\,m). No pair-level difference is significant. With full-RFM candidates, MCR is active more often (77 of 305 runs with FR-count).

\section{Discussion}
\label{sec:discussion}

\subsection{Georeferencing error and its limits}
\label{sec:disc_accuracy}

GeoRefiner corrects $\Phi$sat-2 L1 tiles from the multi-kilometer regime to 4.9--18.4\,m (1.0--3.9 pixels), using only a Sentinel-2 reference and a DEM. These values measure agreement with Sentinel-2; the absolute accuracy also includes the reference's error, better than 7\,m at 95\,\% for refined products \citep{optmpc2026apr}. At Agrigento, Baqaa and Vipiteno, the seed standard deviation is below 0.3\,m, so the remaining error is not caused by random sampling. At these three sites, the mean error vector over the ICPs is 1.3\,m (Agrigento), 2.3\,m (Baqaa) and 2.3\,m (Vipiteno; medians over seeds), comparable to the 95\,\% confidence half-widths of its components (1.8--3.6\,m), so 13 ICPs cannot reliably separate a systematic offset from random error.
The resulting floor of about 5\,m equals one $\Phi$sat-2 pixel and half a Sentinel-2 pixel, the resolution at which ICPs are located on the reference, and cannot be separated from ICP placement and reference error with the present data. Bias-compensated RFMs reach sub-pixel accuracy on commercial imagery \citep{fraser2003bias, grodecki2003block}, but from vendor RFMs and manual GCPs, neither available for $\Phi$sat-2; GeoRefiner trades this accuracy for automation and independence from sensor metadata.

\subsection{Dense versus sparse matching}
\label{sec:disc_matching}

Dense matching gives the most consistent results, supporting the argument that dense correspondence fields constrain the RFM more uniformly than the clustered correspondences of sparse detectors. Density alone does not guarantee reliability, however. With RoMa at Istanbul, two seeds produce a localized error at CP12. With RoMa~v2 at Colorado, two seeds exceed 40\,m while three reach 8.8--9.9\,m; its best hypothesis explains only 32\,\% of the correspondences (RoMa: 48\,\%), and two thirds of its hypotheses fail the denominator check. Clouds and smoke plumes at Colorado (Figure~\ref{fig:five_sites_rgb_viz}e) are a plausible analogue of the open water on which RoMa~v2 places many correspondences, but testing this requires a cloud and smoke mask.

\subsection{Robust estimation}
\label{sec:disc_ransac}

RFM1-LO gains most where outliers are frequent: with RoMa, the best first-order hypothesis explains about 37\,\% of the correspondences at Bolivia and 48\,\% at Colorado, against more than 90\,\% at Agrigento, Baqaa and Istanbul. At $w = 0.37$, a 6-point sample is outlier-free with probability $2.6 \times 10^{-3}$ and a 29-point sample with $3 \times 10^{-13}$: Eq.~\eqref{eq:trials} stops RFM1-LO after about 2,700 trials (observed median at Bolivia: 3,028), whereas 2,000 full-RFM trials almost surely contain no clean sample. Where $w \approx 0.95$, $w^{29} \approx 0.2$ and the strategies differ little. FR-LO shares the selection and local optimization of RFM1-LO yet is no better than FR-count for RoMa, so the gain comes from the hypotheses.

\subsection{Role of the pipeline components}
\label{sec:disc_components}

\paragraph{DEM integration} The viewing angles explain why elevation range alone does not predict the benefit of the DEM. Without heights, the RFM still absorbs the terrain displacement that varies smoothly with $X$ and $Y$; the remainder scales with $\tan\theta_v$ and with the residual relief, i.e.\ the standard deviation of the DEM about a fitted third-order surface within the tile footprint (Table~S10). Residual reliefs of 360\,m at Vipiteno, 58\,m at Agrigento and 92\,m at Colorado predict residual displacements of about 75\,m, 12.5\,m and 3.5\,m, so Colorado's parallax stays below one pixel despite its large elevation range. For several sparse matchers, $h = 0$ helps at low-parallax sites, tentatively because the 19-coefficient model needs fewer inliers and cannot fit matching errors of few, clustered correspondences through height terms.

\paragraph{Height-free denominators} Excluding height from the denominators is supported physically and empirically. For a tile acquired within seconds, parallax is, to first order, linear in height and already represented by the numerators. Denominator height terms add a height-dependent scaling absent from a near-affine pushbroom geometry and constrained only at the heights the correspondences sample \citep{tao2001comprehensive}. Empirically, they bring no benefit for the dense matchers, all significant differences favor their exclusion, and they cause three additional failures and more than twice as many runs with coordinate reversals.

\paragraph{Water filter} Under RFM1-LO, the filter has no significant effect for any matcher: it helps and hurts about equally, and without it robust estimation still rejects 77--96\,\% of RoMa~v2's water correspondences. It is therefore optional: the default results include it, but omitting it would simplify the pipeline and remove the dependency on land polygons, which at about 10\,m can discard valid harbour correspondences. It may still help where few land correspondences remain, a case this benchmark does not cover.

\paragraph{MCR} MCR leaves every dense-matcher map unchanged. Where it acts, it lowers the error in most runs, but it cannot restore a failed fit: most improved maps remain unusable, and where the RFM is wrong over much of the tile, the baseline fitted to it is wrong too, so substitution can increase the error, as for SIFT+NN at Baqaa. MCR is therefore a safeguard against localized reversals, not a remedy for failed fits, and by construction it misses defects that shift the maps without reversing them, such as the Istanbul CP12 error.

\subsection{Limitations}
\label{sec:limitations}

\begin{enumerate}
\item \textbf{Manual initial offset.} The coarse visual estimate of the target position prevents fully unattended operation.
\item \textbf{Reference availability.} A reference within 7--14 days is difficult to obtain in persistently cloudy regions; longer windows and greater spectral dissimilarity are not tested.
\item \textbf{Small benchmark.} Seven tiles were evaluated, with near-cloud-free references (Table~S1); all targets are visibly cloud-free except Colorado, which contains cloud and smoke, but target cloud cover was not quantified.
\item \textbf{Undetected localized errors.} Errors that bias the maps without reversing them occur in individual seeds and cannot currently be identified without ICPs, and $\hat{\theta}_v$ could not be validated against metadata.
\item \textbf{Matcher settings and texture.} Default hyperparameters likely understate several matchers, and featureless tiles are unlikely to yield robust correspondences; at Bolivia, all matchers obtain their lowest inlier ratios, for reasons not yet tested.
\end{enumerate}

\section{Conclusion}
\label{sec:conclusion}

GeoRefiner corrects the multi-kilometer georeferencing errors of $\Phi$sat-2 L1 imagery without ephemeris, attitude records or manually collected GCPs, by fitting a DEM-augmented RFM with height-free denominators to correspondences with a Sentinel-2 L1C reference, estimated from first-order RFM hypotheses with local optimization. On seven diverse tiles, it reduces the RMSE with respect to Sentinel-2 from 5.6--35.9\,km to 4.9--18.4\,m (mean 10.6\,m).

RoMa is the only one of nine matchers below 19\,m at every site; RoMa~v2 is more accurate at five sites but fails in two seeds at Colorado. First-order hypotheses lower the error in most matcher--site pairs, halve RoMa's worst-site error and reduce the hypothesis search time. The DEM reduces RoMa's error 19.8-fold at the Alpine site and 3.7-fold at Agrigento, where the fitted RFMs indicate viewing angles of about 12$^\circ$, and has no effect at near-nadir Colorado. MCR leaves the dense-matcher maps unchanged and lowers the error in most sparse-matcher runs where it acts, but cannot rescue failed fits.

Future work should automate the initial offset, flag localized errors through consensus across seeds, derive water, cloud and smoke masks from the imagery and extend the evaluation to more biomes, seasons and cloud conditions. We release the corrected georeferencing maps to support the reuse of small-satellite archives.

\section*{Acknowledgements}
Data was provided by the European Space Agency (ESA).

\bibliographystyle{elsarticle-harv}
\bibliography{refs}

\end{document}